\documentclass[letterpaper, 10 pt, conference]{ieeeconf}  % Comment this line out if you need a4paper

\IEEEoverridecommandlockouts                              % This command is only needed if 
\usepackage{graphicx} % for pdf, bitmapped graphics files
\usepackage{amsmath} % assumes amsmath package installed
\usepackage{amssymb}  % assumes amsmath package installed
\usepackage{cite} % IEEE numeric citations: [1]--[3]
\usepackage{multirow} % rotated setting column in the main results table
\usepackage{subcaption} % (a)/(b) subfigures
\usepackage{hyperref}

\title{\LARGE \bf
DriveROM: Controllable Autoregressive Driving Video Generation with Read-Only Memory
}

\author{
Jiaxin Wei$^{1}$, Jiancheng Wang$^{2}$, Xiong Wei$^{3}$,
Boni Hu$^{3}$, Haoming Huang$^{3}$, Dongzhuo Wang$^{4}$,\\
Wei Bi$^{3}$, Kaixuan Wang$^{3}$ and Xiaozhi Chen$^{3}$%
\thanks{Work done during an internship at ZYT.}
\thanks{$^{1}$Technical University of Munich}%
\thanks{$^{2}$Jilin University}%
\thanks{$^{3}$ZYT AI Team}%
\thanks{$^{4}$Hunan University}%
}

\IEEEaftertitletext{%
\centerline{\includegraphics[width=\textwidth]{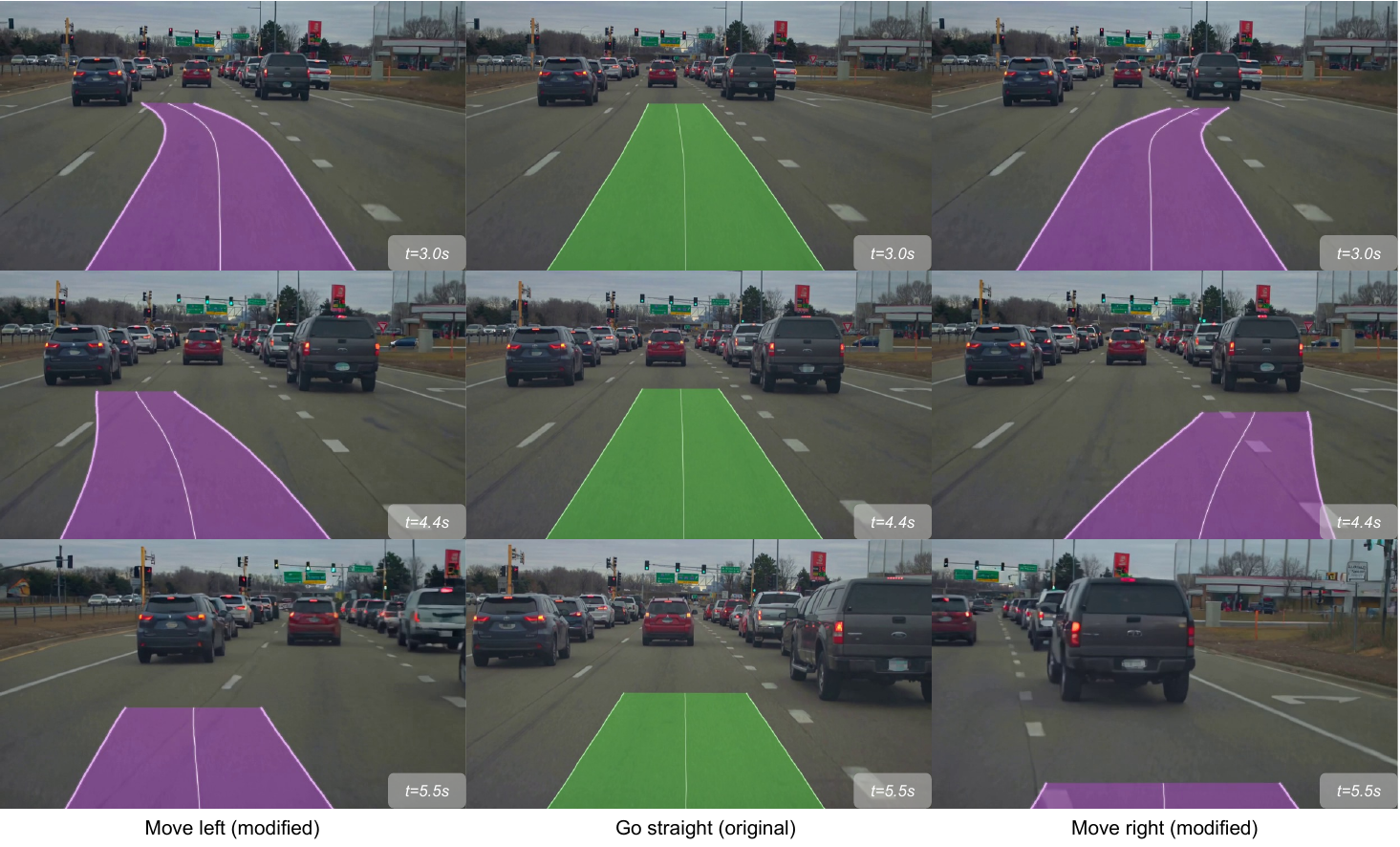}}%
\captionof{figure}{Different trajectory queries from the same driving log. DriveROM autoregressively generates a new video along a requested trajectory while remaining grounded in the provided driving log, turning a recorded scene into a field test.}%
\label{fig:teaser}%
\vspace{0.5\baselineskip}%
}

\begin{document}

\bstctlcite{IEEEexample:BSTcontrol}

\maketitle
\thispagestyle{empty}
\pagestyle{empty}

%%%%%%%%%%%%%%%%%%%%%%%%%%%%%%%%%%%%%%%%%%%%%%%%%%%%%%%%%%%%%%%%%%%%%%%%%%%%%%%%
\begin{abstract}
Closed-loop simulation requires timely visual feedback for planned maneuvers, whereas a recorded driving log can only provide a specific viewpoint. Therefore, we study log-conditioned driving video generation as a rendering component. Given an initial frame, a posed log video, and a query trajectory, a model should be able to autoregressively generate the recorded place from the requested viewpoints. Most existing video generators either imagine a plausible scene, or re-render a source video from explicitly reconstructed geometry. In this work, we present \emph{DriveROM}, which treats the recording as fixed, read-only memory. Camera pose signals enter the generator at two scales, with absolute extrinsics and relative ego-motion increments canonicalized to a shared coordinate frame. Asymmetric attention preserves one-way information flow from the log to the target frames, and the same asymmetry carries over to a key--value cache for a 4-step frame-wise autoregressive rollout. Extensive experiments on real driving videos demonstrate that DriveROM achieves the best PSNR and trajectory accuracy among the evaluated methods while remaining competitive in perceptual quality. Our quantitative protocol measures the same-scene trajectory continuation, complemented by qualitative trajectory queries that diverge from the recorded path. Code: \url{https://github.com/ZYT-AIM/DriveROM}.
\end{abstract}

%%%%%%%%%%%%%%%%%%%%%%%%%%%%%%%%%%%%%%%%%%%%%%%%%%%%%%%%%%%%%%%%%%%%%%%%%%%%%%%%
\section{INTRODUCTION}

Driving logs recorded by fleets capture the real-world roads, traffic, and illumination with full sensor fidelity. Yet each log can only observe the scene along the path that the vehicle actually drove. Such a recording is sufficient for open-loop replay, but not for closed-loop simulation. Once a candidate policy departs from the recorded maneuver, for example, shifting to another lane, the recorded frames no longer reflect what the camera would see, and the feedback between action and observation is lost. Restoring this feedback requires answering a counterfactual question: given the recorded scene, what would the camera have observed along a different trajectory? To this end, we study it as a log-conditioned driving video generation problem. More specifically, given an initial frame, a recorded driving video with per-frame camera poses, and a query trajectory, the model can autoregressively generate the scene along the new trajectory while preserving the identity of the recorded place. The generated motion must follow the query poses so that a single log can enable many alternative maneuvers. Besides, the generation should support autoregressive rollout, allowing the policy to receive the newly generated frames as quickly as possible.

Existing generative models each address part of this task. Driving world models~\cite{drivedreamer, drive-wm, horizondrive} generate controllable and increasingly autoregressive driving video from rich, structured conditions such as text, road maps, object layouts, and ego actions, prioritizing diversity of generation over fidelity to a specific recorded scene. To reproduce real places, CityRAG~\cite{cityrag} and Seoul World Model~\cite{seoulwm} ground generation in city-scale street-view databases, an infrastructure far harder to obtain than a single log. Closer to our setting, camera-controlled video re-rendering methods~\cite{recammaster, hydra, gen3c} take a source video and re-render it along a new camera trajectory: Gen3C~\cite{gen3c} conditions generation on an explicit point cache lifted from monocular depth, which tightly binds its output to the reconstructed geometry, whereas ReCamMaster~\cite{recammaster} and HyDRA~\cite{hydra} encode the source video as tokens but are trained on synthetic multi-camera data due to the scarcity of real paired data. More recent interactive world models with memory mechanisms either retrieve from the model's own generated history~\cite{worldplay, contextasmemory} or rely on long-context attention~\cite{lingbot-world}, in which memory accumulates from generated frames rather than from a clean anchor.

Our key insight is that a driving log is fixed evidence, not an accumulating error-prone history. A log segment is relatively short and metrically posed, so it can be fully kept and read under a one-way information flow, in which the log can be retrieved by generated frames while nothing generated can alter it. DriveROM realizes this idea on a pretrained video generative model through three main components. Dual-scale camera conditioning injects absolute pose and inter-frame ego-motion into the generator, both expressed in the common coordinate system; hence, queries into the log can reflect the requested viewpoint while preserving subtle motion. A read-only log memory results in context tokens that attend only within the log and can be retrieved by target tokens at native resolution. Finally, memory-aware causal generation turns the customized bidirectional model into a few-step frame-wise autoregressive one. It prefills the log once and commits each generated latent frame to a key-value (KV) cache, so that the frame being denoised can jointly retrieve from the log and its own history. Applying dropout to the log conditioning further yields a general mode that can operate from the initial frame and target camera poses alone. To handle the bottleneck of insufficient paired driving data, we recombine partially overlapping segments of a single log into context--target pairs, which applies directly to archived single-pass logs. Our contributions are summarized as follows:
\begin{itemize}
    \item We formulate log-conditioned driving video generation as a rendering component to autoregressively generate trajectory-following video of the recorded scene.
    \item We present DriveROM, which combines dual-scale camera conditioning, read-only log memory, and memory-aware causal generation with a data scheme that constructs training pairs from single-pass logs.
    \item We evaluate DriveROM on several autonomous driving datasets, achieving the best PSNR and trajectory accuracy, and we perform ablations to quantify the significance of each component.
\end{itemize}

\begin{figure*}[t]
\centering
\includegraphics[width=0.85\textwidth]{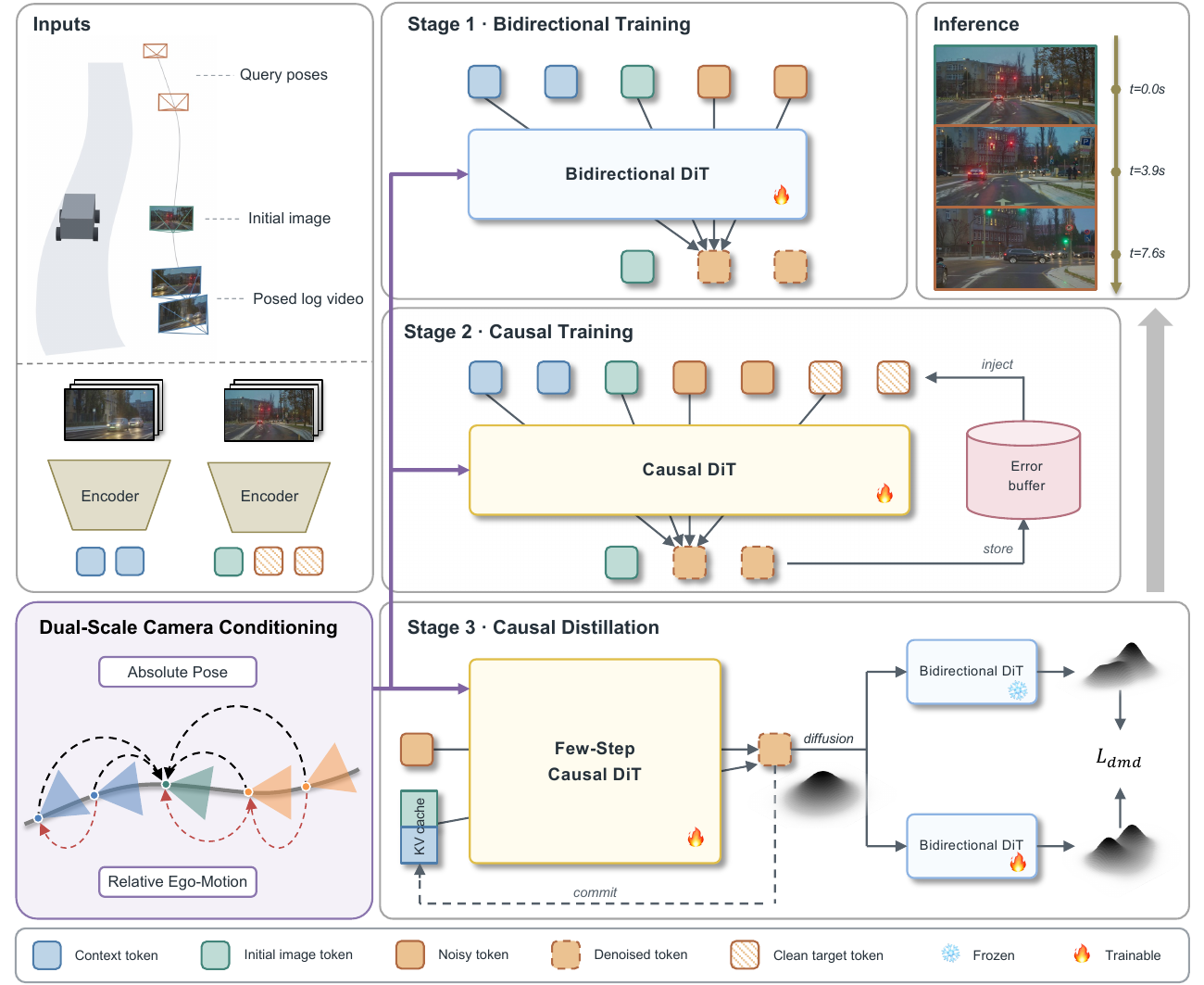}
\caption{System overview of DriveROM. Given an initial image, a posed log video, and a series of query poses, a generator trained in three stages autoregressively generates frames along the query trajectory in a few denoising steps.}
\label{fig:overview}
\end{figure*}

\section{RELATED WORK}

% \noindent\textbf{Driving World Models.}
\subsection{Driving World Models}
Most generative driving models synthesize videos from structured descriptions of the scene. DriveDreamer~\cite{drivedreamer} and Drive-WM~\cite{drive-wm} establish conditioning on road maps, 3D bounding boxes, and ego actions, the latter across multiple views and with planning in the loop. Vista~\cite{vista} extends to versatile action controls from high-level commands to low-level angle and speed maneuvers. HorizonDrive~\cite{horizondrive} additionally stabilizes autoregressive rollout with a rollout-capable teacher for long-horizon streaming, while MagicDrive-V2~\cite{magicdrive-v2} scales to higher resolution and longer clips for the multi-view geometry-conditioned setting. GAIA-2~\cite{gaia2} moves beyond geometry to scene attributes such as weather, time of day, and road semantics, and even across different camera rigs. These conditions control what kind of scene should be generated, but do not preserve a specific scene. To ground generation in real locations, CityRAG~\cite{cityrag} and Seoul World Model~\cite{seoulwm} leverage city-scale street-view databases for reference. DriveROM instead requires only a single log to achieve the same goal, avoiding the need for a pre-built city-scale corpus.

% \noindent\textbf{Video-to-Video Generation.}
\subsection{Video-to-Video Generation}
Closest to our conditioning are methods that take a source video and re-render it along a new path, building upon camera-controlled video generation~\cite{motionctrl, cameractrl, trajectorycrafter}. Both FreeVS~\cite{freevs} and StreetCrafter~\cite{streetcrafter} render colored LiDAR point clouds as the conditioning, while ReCamDriving~\cite{recamdriving} turns to 3D Gaussian Splatting reconstructions~\cite{3dgs} for dense cues. Gen3C~\cite{gen3c} builds a 3D point cache from input video via depth unprojection. Although explicit geometry can provide strong constraints on novel viewpoints, it also induces sparse, incomplete intermediate projections that may contain errors, thereby hindering generation quality. Another line of work directly encodes the source video as tokens. ReCamMaster~\cite{recammaster} investigates various video conditioning mechanisms, and HyDRA~\cite{hydra} further compresses the source video tokens using a learned tokenizer and retrieves a subset for each target frame. Despite their effectiveness, they both create dedicated, synchronized multi-camera video datasets using Unreal Engine 5 for training. In contrast, we construct training pairs from real-world driving logs that cover diverse scenarios and ego trajectories.

% \noindent\textbf{Interactive World Models with Memory.}
\subsection{Interactive World Models with Memory}
Memory is an important component of interactive world models, as revisiting a place must be consistent with previous generations. Context-as-Memory~\cite{contextasmemory} and WorldPlay~\cite{worldplay} retrieve earlier frames by checking field-of-view overlap. WorldMem~\cite{worldmem} maintains a memory bank keyed by pose and timestamp of historical frames, while VMem~\cite{vmem} indexes past views by the observed surface elements. LingBot-World~\cite{lingbot-world} instead relies on attention over a long context to mitigate drift. Across this line, memory is accumulated from the model's own generations, so previously synthesized content becomes evidence for subsequent frames. DriveROM, however, treats a real-world log video as read-only memory, providing the generator with a clean, fixed reference.

\begin{figure*}[htbp]
\centering
\begin{subfigure}[b]{0.68\textwidth}
        \centering
        \includegraphics[width=\textwidth]{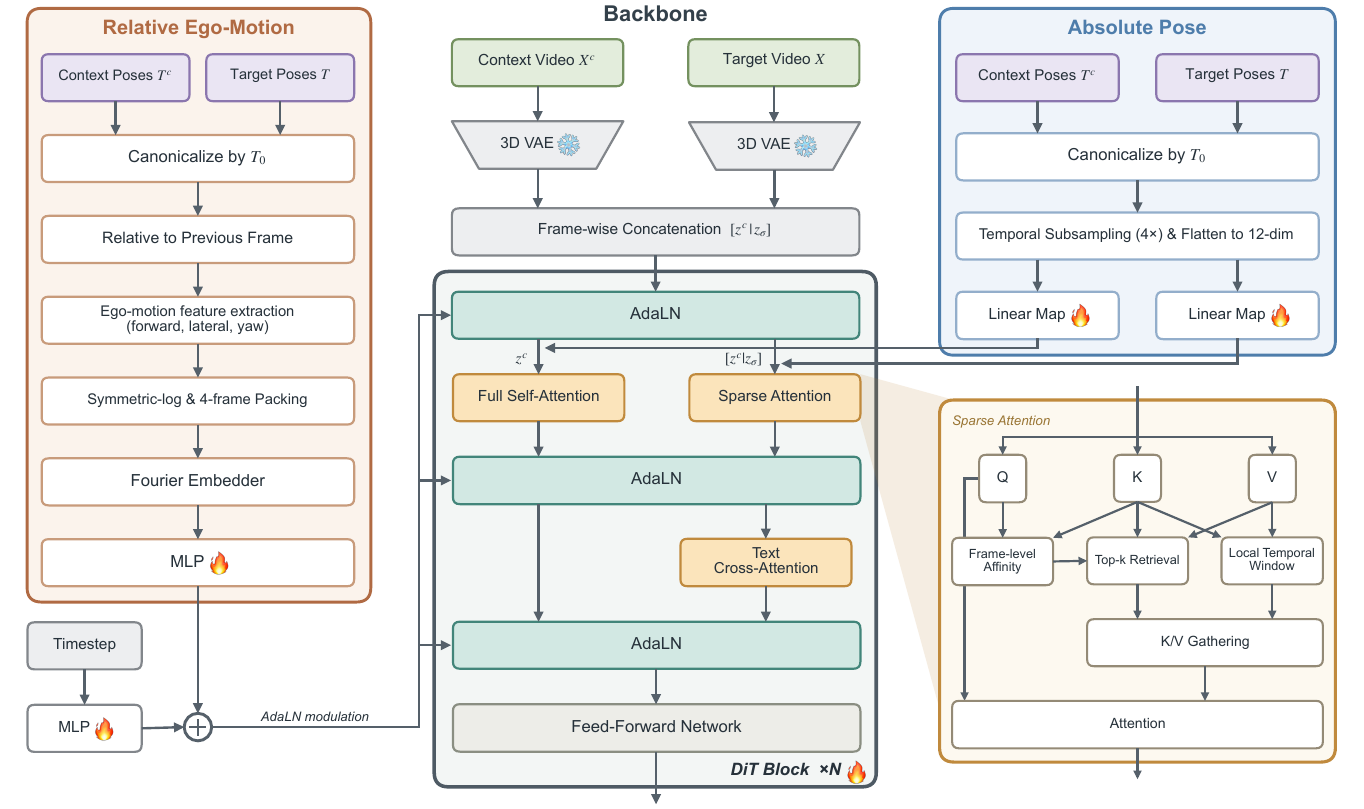}
        \caption{Architecture of the bidirectional DriveROM model.}
        \label{fig:architecture}
\end{subfigure}
\hfill
\begin{subfigure}[b]{0.3\textwidth}
        \centering
        \includegraphics[width=\textwidth]{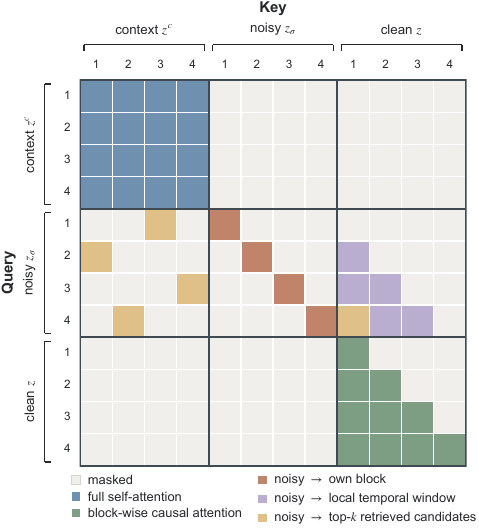}
        \caption{Illustration of causal attention mask.}
        \label{fig:attention_mask}
\end{subfigure}
\caption{Training details of DriveROM. (a) The bidirectional model is trained in Stage~1, where absolute poses are added to the tokens of the corresponding stream, relative ego-motion increments modulate each latent via AdaLN, and the read-only log memory maintains the asymmetry between the context and target streams. (b) The attention mask used in Stage~2 causal training, with the causal block size set to 1, i.e., each block contains a single latent frame.}
\label{fig:training_details}
\end{figure*}

\section{METHOD}

Given an initial image \(I_0\), a recorded driving log video \(X^{c} \in \mathbb{R}^{F^c\times C\times H\times W}\) with per-frame extrinsics \(\{T^{c}_{i} \in \mathbb{R}^{4\times 4}\}_{i=1}^{F^c}\), and a query trajectory\(\{T_{j} \in \mathbb{R}^{4\times 4}\}_{j=1}^{F}\), DriveROM generates a target video \(X \in \mathbb{R}^{F\times C\times H\times W}\) of that same place along the new path autoregressively. The pipeline consists of three components: a \emph{dual-scale camera conditioning} that injects absolute pose and inter-frame ego-motion in a shared coordinate system, a \emph{read-only log memory} that isolates context from target, and \emph{memory-aware causal generation} that produces the final few-step autoregressive (AR) model based on the log and the generated frames.

It is expensive and time-consuming to manually curate a large-scale dataset of real-world context--target pairs. We therefore split each single-pass driving log into short clips that typically contain a partially overlapping region and, at training time, sample a target clip together with another clip of the same scene as context. The two clips are independently encoded by the frozen 3D VAE, yielding the context \(z^c\) and the target latent frames \(z\), respectively. Since the clips come from a single continuous log, they depict the same scene while differing in viewpoint. In the forward process, a clean latent \(z\) is linearly interpolated toward Gaussian noise \(\epsilon\sim\mathcal{N}(0,I)\) as \(z_{\sigma}=(1-\sigma)z+\sigma\epsilon\), where the noise level \(\sigma\in[0,1]\) is drawn from the training schedule and indexes the path from data at \(\sigma=0\) to noise at \(\sigma=1\). In the reverse process, the network \(v_{\theta}\) learns to predict the velocity of this path \(v=\mathrm{d}z_{\sigma}/\mathrm{d}\sigma=\epsilon-z\) from both the log memory and the corrupted latent, \(Z=[z^{c}\mid z_{\sigma}] \in \mathbb{R}^{2f\times c\times h\times w}\), concatenated along the temporal dimension.

\subsection{Dual-Scale Camera Conditioning}
\label{sec:camera}

The most intuitive way is to use the absolute pose to locate each frame. We first express every pose in a canonical coordinate system to unify the two video streams. Let \(T_{0}\) be the camera-to-world transformation matrix of the first target frame. Every context and target pose is then mapped by
\begin{equation*}
\widetilde{T}^c_{i}=(T_{0})^{-1}T^{c}_{i}, \quad \widetilde{T}_{j}=(T_{0})^{-1}T_{j}.
\end{equation*}
The first target pose becomes the identity, so the query trajectory is a displacement from the starting point \(I_0\), and the context poses locate the log relative to that start. The upper \(3\times 4\) block of \(\widetilde{T}^c_{i}\) and \(\widetilde{T}_{j}\) is flattened to a 12-dimensional vector at each latent frame. Note that original poses are subsampled according to the 3D VAE's temporal compression factor. These vectors are then embedded by linear layers and added to the corresponding tokens before self-attention, enabling implicit viewpoint query in this canonical frame.

In absolute scale, the translation component often grows rapidly along the drive and can easily dominate the subtle motion of the ego-vehicle. We therefore leverage a second, relative-scale pose at a frame rate to describe the instantaneous motion, namely, how fast it advances, how far it drifts laterally, and how quickly it yaws. The relative transform between two consecutive frames is given by \(\Delta T_{j}=(\widetilde{T}_{j-1})^{-1}\widetilde{T}_{j}\) with rotation \(\Delta R_{j}\) and translation \(\Delta t_{j}\). We then derive three interpretable components,
\begin{equation*}
u_{j}=\Big(\gamma(\Delta t_{j,z}),\gamma(\Delta t_{j,x}),\gamma\big(\operatorname{atan2}(\Delta R_{j,13},\Delta R_{j,33})\big)\Big),
\end{equation*}
which represents forward translation, lateral translation, and yaw, respectively. As the three channels differ by orders of magnitude, each is squashed into \([-1,1]\) by a symmetric-log \(\gamma(a)=\operatorname{sign}(a)\log(1+s|a|)/\log(1+s\,a_{\max})\), where \(a_{\max}\) is the per-channel magnitude at which \(\gamma\) saturates to \(\pm 1\) and \(s\) controls the slope near zero~\cite{gaia2}. To match the 3D VAE stride, the relative pose increments of four consecutive frames are packed into a vector \(\dot{u} \in \mathbb{R}^{12}\) as a latent feature and further encoded by a Fourier embedder
\begin{equation*}
\mathcal{F}(\dot{u})=\Big[\dot{u}\mid\big\{\sin(2^{b}\dot{u}),\,\cos(2^{b}\dot{u})\big\}_{b=0}^3\Big],
\end{equation*}
Unlike the absolute pose, which has to be comparable across frames, relative ego-motion focuses on governing the motion of a single frame. Hence, \(\mathcal{F}(\dot{u})\) is fed into an MLP and added to the time embedding of the corresponding latent frame. Through adaptive layer normalization, it rescales and shifts every token of that latent frame. Note that the above process applies to both context and target poses as shown in Fig.~\ref{fig:architecture}. We perform ablation using both pose scales, absolute pose only, and relative ego-motion only in Section~\ref{sec:experiments}.

\subsection{Read-Only Log Memory}
\label{sec:memory}

The two closest video-to-video generators to ours make the context and the target tokens share a single attention volume. Specifically, ReCamMaster~\cite{recammaster} applies full self-attention to the joint sequence \(Z\), while the HyDRA~\cite{hydra} implementation compresses it via a memory tokenizer, blurring the boundary between context and target. In both cases, the hidden states of the context are recomputed in every transformer block and inevitably attend to the current noisy target. However, the context should remain a clean reference for scene identity throughout the generation. We therefore constrain the information flow to one direction, making the context tokens read-only to the target tokens.

Our DriveROM is built upon a pretrained video transformer~\cite{wan}. Context tokens perform full self-attention only among themselves within each block, and their denoising timestep is fixed at zero, so the context stream is a clean condition rather than a noisy estimate. Moreover, text cross-attention is applied to target tokens only to avoid contamination from the text prompt. For efficiency considerations, we retrieve top-\(k\) candidates over \(Z\) for each target latent frame based on frame-level affinities following~\cite{hydra}. Queries and keys are averaged over spatial dimension \(h\times w\) to obtain frame embeddings \(\bar{Q}_{m}\) and \(\bar{K}_{n}\), and the affinity is
\begin{equation*}
A_{m, n}=\bar{Q}_{m}^{\top}\bar{K}_{n},
\quad
m\in\{1,\ldots,f\},
\quad
n\in\{1,\ldots,2f\},
\end{equation*}
The affinity \(A\) ranks whole frames by spatially pooled similarity, so the temporal neighbors of the target latent \(m\) are not necessarily selected. Since those temporal neighbors usually carry the fine-grained correspondence that keeps motion and appearance continuous across consecutive frames, we always attend to a local window of \(l\) target latent frames centered at \(m\), and exclude these frames from the top-\(k\) selection to avoid redundancy. The two sparse sets are then concatenated on the latent frame channel, resulting in \(K, V \in \mathbb{R}^{(l+k)\times (h\times w) \times d}\). Note that the retrieved keys and values of \(z^{c}\) are from the dedicated context-only attention. During training, the context stream is dropped entirely with a fixed probability, allowing the model to operate from the initial frame \(I_0\) and query poses alone.

\subsection{Memory-Aware Causal Generation}
\label{sec:causal}

Closed-loop simulation requires immediate feedback from the generator upon the policy's output of an action. We therefore adopt existing recipes~\cite{causvid,self-forcing,dmd2} to turn the bidirectional model into a few-step frame-wise autoregressive generator, integrating dual-scale camera conditioning and the read-only log memory described above. Training proceeds in three stages as illustrated in Fig.~\ref{fig:overview}.

\noindent\textbf{Inference.}
At inference, the log is fixed: it is prefilled once into a history cache, and the first target frame is pinned to \(I_0\) as an anchor. Every subsequent step denoises the current target latent against \([z^{c}\mid\text{committed target}]\) and then commits the clean result. Denoising only reads the KV cache, and the commit is the only write, so the one-way information flow in Section~\ref{sec:memory} carries over from attention masks to the cache.

\noindent\textbf{Stage~1: Bidirectional Transformer Training.}
This stage trains the customized bidirectional model with extended capabilities, i.e., the ability to follow the query trajectory and preserve the scene identity, for the subsequent two stages. The flow matching loss is
\begin{equation}
\mathcal{L}=\mathbb{E}_{z,\epsilon,\sigma}\Big[
\lambda(\sigma)\,
\big\|
v_{\theta}\big([z^{c}\mid z_{\sigma}]\big)_{\mathcal{M}}
-\big(\epsilon-z\big)_{\mathcal{M}}\big\|^{2}
\Big],
\label{eq:loss}
\end{equation}
a mean squared error against the velocity target, where \(\lambda\) is the timestep weight and \(\mathcal{M}=\{m>1\}\) indexes the noisy target latents. The context is held at \(\sigma=0\) and the image anchor \(m=1\) is excluded from the loss, so this is a target-only objective.

\noindent\textbf{Stage~2: Causal Training.}
To train the causal model, we modify the teacher-forcing procedure to incorporate additional memory injection alongside the ground truth for target frames. Specifically, we run teacher-forcing on the tripled sequence \([z^{c}\mid z_{\sigma} \mid z] \in \mathbb{R}^{3f\times c\times h\times w}\). Note that \(z\) is a clean copy of the target that stands in for the ``generated'' frames, hence reuses the rotary position encoding and camera features of \(z_{\sigma}\). As standard, \(z\) uses block-wise causal self-attention. With one latent frame per block, a clean latent can only attend to clean target latents up to itself to respect causality. Meanwhile, the context \(z^c\) still self-attends only within itself as in Stage~1. For noisy target \(z_{\sigma}\), the affinity \(A\) is now formed against \([z^{c}\mid z]\) rather than \([z^{c}\mid z_{\sigma}]\). As a result, a noisy latent attends to itself, to a local window over the clean latents preceding it, and to its top-\(k\) retrieved latents from the context and strictly past clean target based on the affinity. Fig.~\ref{fig:attention_mask} summarizes the resulting attention mask. Noise levels are chosen per frame, with the context and the image anchor fixed at \(\sigma=0\), and the loss takes a similar form as Eq.~\eqref{eq:loss}.

Since the actual generated frames encountered during inference are not as clean as the ground truth, we further inject the model's own noise and latent residuals into the target streams to mitigate the train-inference gap~\cite{svi}. From the prediction error \(e=v_{\theta}(\cdot)-(\epsilon-z)\), we recover the noise and latent residuals
\begin{equation*}
\delta^{\epsilon}=(1-\sigma)e,
\quad
\delta^{z}=-\sigma e,
\end{equation*}
buffer them by timestep and, at later iterations, inject \(\delta^{\epsilon}\) into \(\epsilon\) and \(\delta^{z}\) into the clean latent used to form \(z_{\sigma}\) and into the clean history \(z\), each with a certain probability. The context \(z^{c}\) is never corrupted.

\noindent\textbf{Stage~3: Causal Distillation.}
Finally, we distill the causal model from Stage~2 into a few-step sampler by distribution matching~\cite{dmd2} under a self-forcing rollout~\cite{self-forcing}. The rollout follows the inference path: the context is prefilled once, each latent frame walks the few-step schedule, and the committed frame enters the KV cache without gradient flow, so the generator is trained against the same read-only history it will meet at test time rather than ground truth frames as in Stage~2. Distribution matching compares a \emph{real} score of the data distribution with a \emph{fake} score of the generator distribution. Concretely, a frozen teacher \(v_{\phi}\) and a critic \(v_{\psi}\), both initialized from the bidirectional model of Stage~1 and conditioned on the same \(z^{c}\) and camera features, give the real and the fake scores, respectively. The critic is trained on detached rollouts with a loss of a similar form to Eq.~\eqref{eq:loss}. Let \(\hat{z}\) be a rollout. We corrupt it at a sampled \(\sigma\) and feed it to the score networks, so the predicted velocities can be converted to clean estimates by 
\begin{equation*}
z_0^{\phi}=\hat{z}_{\sigma}-\sigma\,v_{\phi}\big([z^{c}\mid \hat{z}_{\sigma}]\big),
\quad
z_0^{\psi}=\hat{z}_{\sigma}-\sigma\,v_{\psi}\big([z^{c}\mid \hat{z}_{\sigma}]\big).
\end{equation*}
The generator closes the gap between the two,
\begin{equation*}
g=\frac{\big(z^{\psi}_{0}-z^{\phi}_{0}\big)}{\omega},
\qquad
\omega=\frac{\big\|\hat{z}-z^{\phi}_{0}\big\|_{1}}{f\,c\,h\,w},
\end{equation*}
by minimizing \(\mathcal{L}_{dmd}=\tfrac{1}{2}\big\|\hat{z}-\mathrm{stopgrad}\big(\hat{z}-g\big)\big\|^{2}\), where the mean absolute deviation \(\omega\) normalizes the gradient scale. The generator and critic are updated alternately, so that the critic keeps following the generator it supervises.

\begin{table*}[t]
\centering
\caption{Quantitative results of trajectory continuation. RotErr is reported in radians and TransErr in meters. \textbf{Bold} and \underline{underlined} denote the best and second-best results within each input setting, respectively. $^\ast$ denotes our reproduction with the same backbone and training data as DriveROM.}
\label{tab:main_results}
\small
\setlength{\tabcolsep}{10.0pt}
\renewcommand{\arraystretch}{1.08}
\begin{tabular}{clccccccc}
\hline
& Method & PSNR$\uparrow$ & SSIM$\uparrow$ & LPIPS$\downarrow$ &
RotErr$\downarrow$ & TransErr$\downarrow$ &
FID$\downarrow$ & FVD$\downarrow$ \\
\hline
\multirow{4}{*}{\rotatebox[origin=c]{90}{I2V}}
& Vista & \underline{17.09} & \underline{0.618} & \underline{0.491} &
1.21 & \underline{1.34} & 36.46 & 450.40 \\
& Gen3C (I2V) & 16.76 & 0.608 & 0.510 &
1.42 & 4.52 & \textbf{22.73} & 413.48 \\
& LingBot-World & 16.91 & 0.587 & 0.498 &
\underline{1.00} & 1.37 & \underline{26.85} & \underline{276.23} \\
& \textbf{DriveROM (I2V)} & \textbf{19.21} & \textbf{0.646} & \textbf{0.378} &
\textbf{0.20} & \textbf{0.39} & 35.04 & \textbf{167.80} \\
\hline
\multirow{4}{*}{\rotatebox[origin=c]{90}{V2V}}
& Gen3C (V2V) & 18.18 & 0.627 & 0.431 &
0.67 & 2.76 & \textbf{20.61} & 200.84 \\
& ReCamMaster$^\ast$ & \underline{23.34} & \textbf{0.778} & \textbf{0.181} &
\underline{0.19} & \underline{0.57} & 48.45 & \textbf{74.53} \\
& HyDRA$^\ast$ & 21.95 & 0.723 & 0.255 &
0.33 & 0.69 & 48.35 & 101.35 \\
& \textbf{DriveROM (V2V)} & \textbf{23.62} & \underline{0.760} & \underline{0.190} &
\textbf{0.13} & \textbf{0.41} & \underline{41.54} & \underline{79.65} \\
\hline
\end{tabular}
\end{table*}

\subsection{Implementation Details}
\label{sec:impl}

We build on Wan~2.2 TI2V-5B~\cite{wan}, which encodes 81 frames at \(480\times 832\) into 21 latent frames. The symmetric-log constants \((s,a_{\max})\) for ego-motion differ per channel: \((1,2.5)\) meters for forward translation, \((10^{3},10^{-2})\) meters for lateral drift, and \((10^{3},\pi/300)\) radians for yaw. Besides, every target latent keeps \(l=3\) neighbors and retrieves top-\(k=5\) candidates. Stages~1 and ~2 both run at a learning rate \(1\times 10^{-5}\). During Stage~1 training, we drop the log input with probability \(0.1\) to enable the log-free mode. Causal generation commits one latent frame per block with the image anchor kept as an attention sink. Stage~3 distills a 4-step sampler from the Stage~2 weights, using a frozen Stage~1 teacher and a critic that also initializes from Stage~1. The critic takes five updates per generator update, at a learning rate \(4\times 10^{-7}\) against \(2\times 10^{-6}\) for the generator.

\begin{figure*}[t]
\centering
\begin{subfigure}{0.495\textwidth}
\centering
\includegraphics[width=\textwidth]{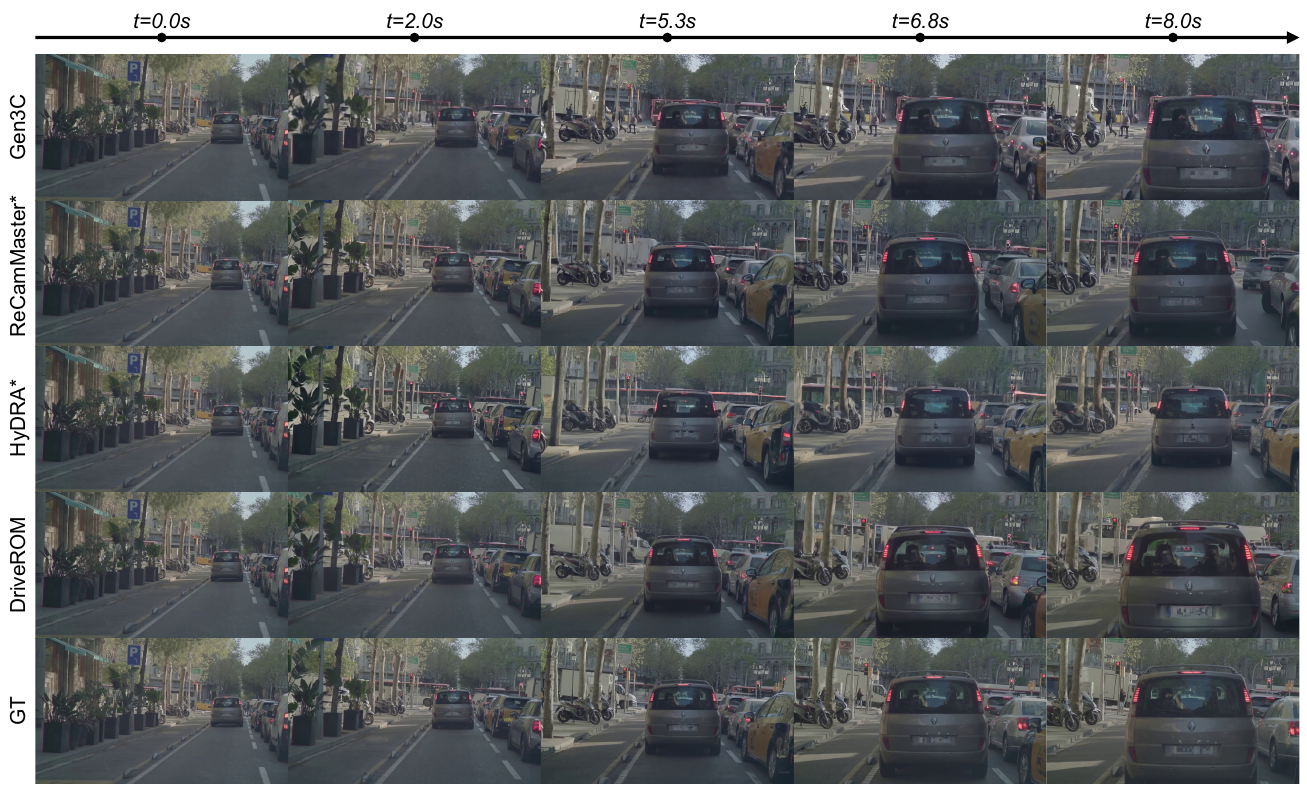}
\caption{Gradual braking to a stop.}
\label{fig:qualitative_v2v_a}
\end{subfigure}
\hfill
\begin{subfigure}{0.495\textwidth}
\centering
\includegraphics[width=\textwidth]{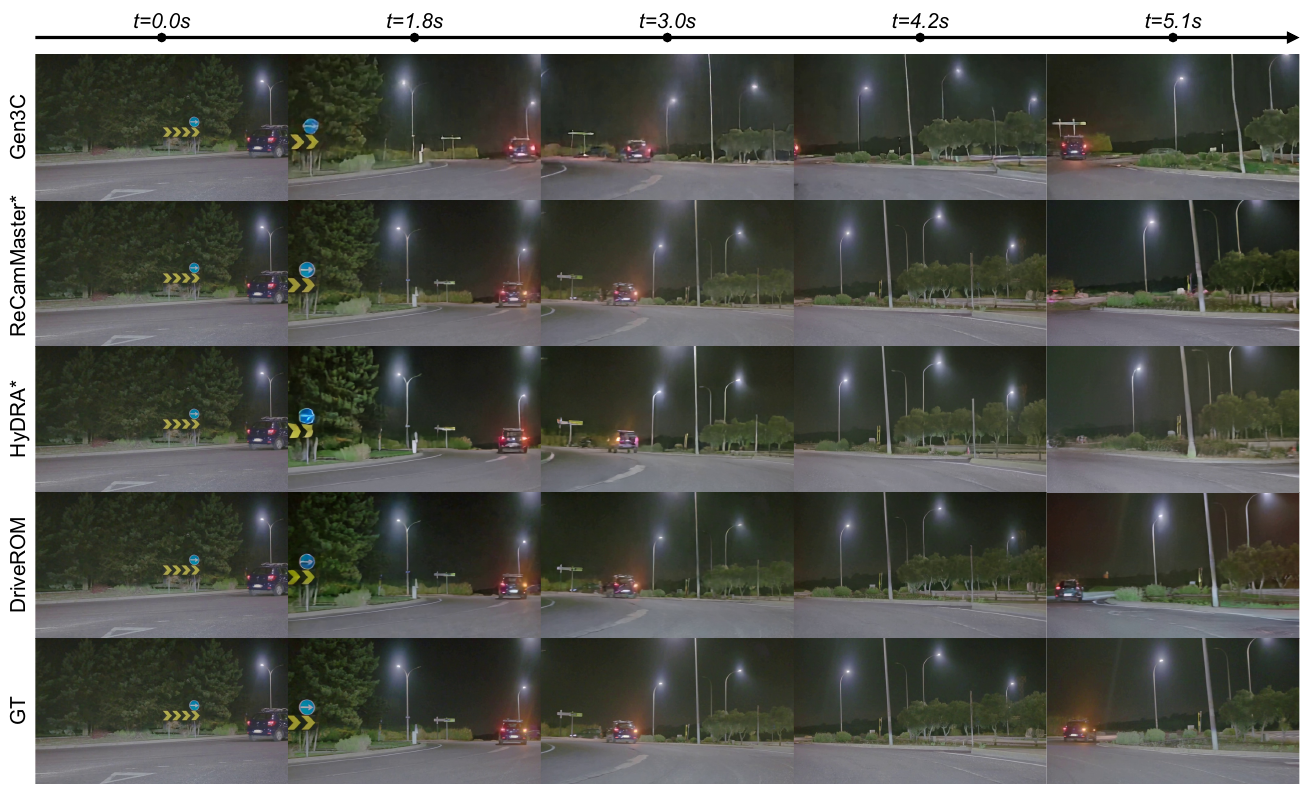}
\caption{Consecutive turns.}
\label{fig:qualitative_v2v_b}
\end{subfigure}
\caption{Qualitative comparison of V2V methods. (a) The ego-vehicle brakes gradually until it stops. The final stop position at $t=8.0$\,s shows that ReCamMaster$^\ast$ and HyDRA$^\ast$ follow the query trajectory less accurately than DriveROM, while Gen3C freezes the entire scene once the trajectory leaves the reconstructed region ($5.3$--$8.0$\,s) and merely pushes the camera forward. (b) The ego-vehicle takes consecutive turns, during which the leading vehicle exits the view at $4.2$\,s and re-enters at $5.1$\,s. Only DriveROM generates it correctly, whereas it vanishes in ReCamMaster$^\ast$ and HyDRA$^\ast$, and Gen3C deviates noticeably from the ground truth pose.}
\label{fig:qualitative_v2v}
\end{figure*}

\section{EXPERIMENTS}
\label{sec:experiments}

\subsection{Experimental Setup}
\noindent\textbf{Datasets and evaluation protocol.}
We train on driving logs from Waymo~\cite{waymo}, nuScenes~\cite{nuscenes}, Argoverse~2~\cite{argoverse2}, and the NVIDIA PhysicalAI-Autonomous-Vehicles dataset~\cite{physicalai-av}, yielding approximately \(720{,}000\) clips. The evaluation set contains 200 held-out videos covering various scenarios and trajectories. These datasets do not provide paired recordings of the same place along different trajectories, so the evaluation protocol follows the pairing scheme used during training: a context clip and a target clip are sampled from the same log with partially overlapping trajectories. Given the first frame of the target clip and the target camera trajectory, image-to-video (I2V) methods are expected to generate a plausible video, while video-to-video (V2V) methods additionally consume a context clip to ground the generated scene. This protocol measures same-scene trajectory continuation, for which the recorded target provides frame-aligned ground truth.

\noindent\textbf{Metrics.}
We measure frame fidelity with PSNR, SSIM, and LPIPS~\cite{lpips}, and generation quality with FID~\cite{fid} and FVD~\cite{fvd}. The pose accuracy is scored by Depth Anything~3 (DA3)~\cite{da3}. DA3 estimates a world-to-camera trajectory from each generated video, which we invert to camera-to-world poses. We then canonicalize the estimated and ground truth trajectories at their first frame and align the estimate to the ground truth with an Umeyama similarity transformation. \emph{RotErr} is the mean per-frame geodesic rotation error on $\mathrm{SO}(3)$ in radians, and \emph{TransErr} is the mean Euclidean distance between the aligned camera centers in meters.

\noindent\textbf{Baselines.}
We compare methods under two input settings. The no-log mode of DriveROM is evaluated against the I2V baselines Vista~\cite{vista}, LingBot-World~\cite{lingbot-world}, and the Gen3C (I2V)~\cite{gen3c} checkpoint. The V2V comparisons include the Gen3C(V2V) checkpoint, as well as ReCamMaster~\cite{recammaster} and HyDRA~\cite{hydra}. For a controlled comparison, we reproduce the latter two with the same backbone and paired driving data as ours, and mark these results with $^\ast$.

\begin{table*}[t]
\centering
\caption{Ablation of camera conditioning.}
\label{tab:camera_ablation}
\small
\setlength{\tabcolsep}{6.0pt}
\renewcommand{\arraystretch}{1.08}
\begin{tabular}{cc|ccccccc}
\hline
Absolute RT & Relative ego-motion &
PSNR$\uparrow$ & SSIM$\uparrow$ & LPIPS$\downarrow$ &
RotErr$\downarrow$ & TransErr$\downarrow$ &
FID$\downarrow$ & FVD$\downarrow$ \\
\hline
$\checkmark$ & -- &
\underline{23.29} & \underline{0.754} & \underline{0.202} &
\underline{0.17} & 0.57 & \textbf{39.86} & \underline{82.35} \\
-- & $\checkmark$ &
22.48 & 0.724 & 0.228 &
0.22 & \underline{0.49} & \underline{39.89} & 88.93 \\
$\checkmark$ & $\checkmark$ &
\textbf{23.62} & \textbf{0.760} & \textbf{0.190} &
\textbf{0.13} & \textbf{0.41} & 41.54 & \textbf{79.65} \\
\hline
\end{tabular}
\end{table*}

\begin{table*}[t]
\centering
\caption{Ablation of different model variants.}
\label{tab:variant_ablation}
\small
\setlength{\tabcolsep}{6.0pt}
\renewcommand{\arraystretch}{1.08}
\begin{tabular}{lccccccc}
\hline
DriveROM variant & PSNR$\uparrow$ & SSIM$\uparrow$ & LPIPS$\downarrow$ &
RotErr$\downarrow$ & TransErr$\downarrow$ &
FID$\downarrow$ & FVD$\downarrow$ \\
\hline
Bidirectional (I2V) & 19.21 & 0.646 & 0.378 &
\underline{0.20} & \textbf{0.39} & \textbf{35.04} & 167.80 \\
Bidirectional (V2V) & \underline{23.62} & \underline{0.760} &
\underline{0.190} & \textbf{0.13} & \underline{0.41} &
\underline{41.54} & \underline{79.65} \\
4-step AR (V2V) & \textbf{23.71} & \textbf{0.783} & \textbf{0.184} &
0.21 & 0.63 & 44.70 & \textbf{79.14} \\
\hline
\end{tabular}
\end{table*}

\subsection{Results}
Table~\ref{tab:main_results} reports the quantitative comparison. DriveROM achieves the most accurate camera control and the highest PSNR across both input settings, demonstrating strong adherence to query trajectory while remaining faithful to the given first frame or driving log.

Within the V2V setting, the three baselines fall short in different respects. ReCamMaster$^\ast$ is marginally ahead on SSIM, LPIPS, and FVD, yet it underperforms on PSNR and on both pose metrics. As it uses full self-attention over the concatenated context--target sequence, attention grows quadratically with the length of this sequence, and the context cannot be cached into a fixed quantity and reused by a causal rollout. HyDRA$^\ast$ shares our backbone, paired training data, and retrieval budget, yet performs worse on every metric. Gen3C is built on an explicit 3D point cache, and its results expose the limitation when the query trajectory exceeds the reconstruction scope: a TransErr of $2.76$\,m, $6.7\times$ larger than ours, together with several other metrics that even worse than our I2V result due to its struggles under high-speed scenarios. This point cache is unprojected from estimated monocular depth, so potential depth error is baked into the rendered condition before denoising begins. The no-log mode of DriveROM is a byproduct of context dropout, yet it still surpasses other I2V baselines in pixel fidelity and pose accuracy. Figure~\ref{fig:teaser} complements the trajectory continuation benchmark with queries that depart from the recorded path. Because no real video exists along new paths, we report these examples qualitatively.

\begin{figure}[t]
\centering
\includegraphics[width=\columnwidth]{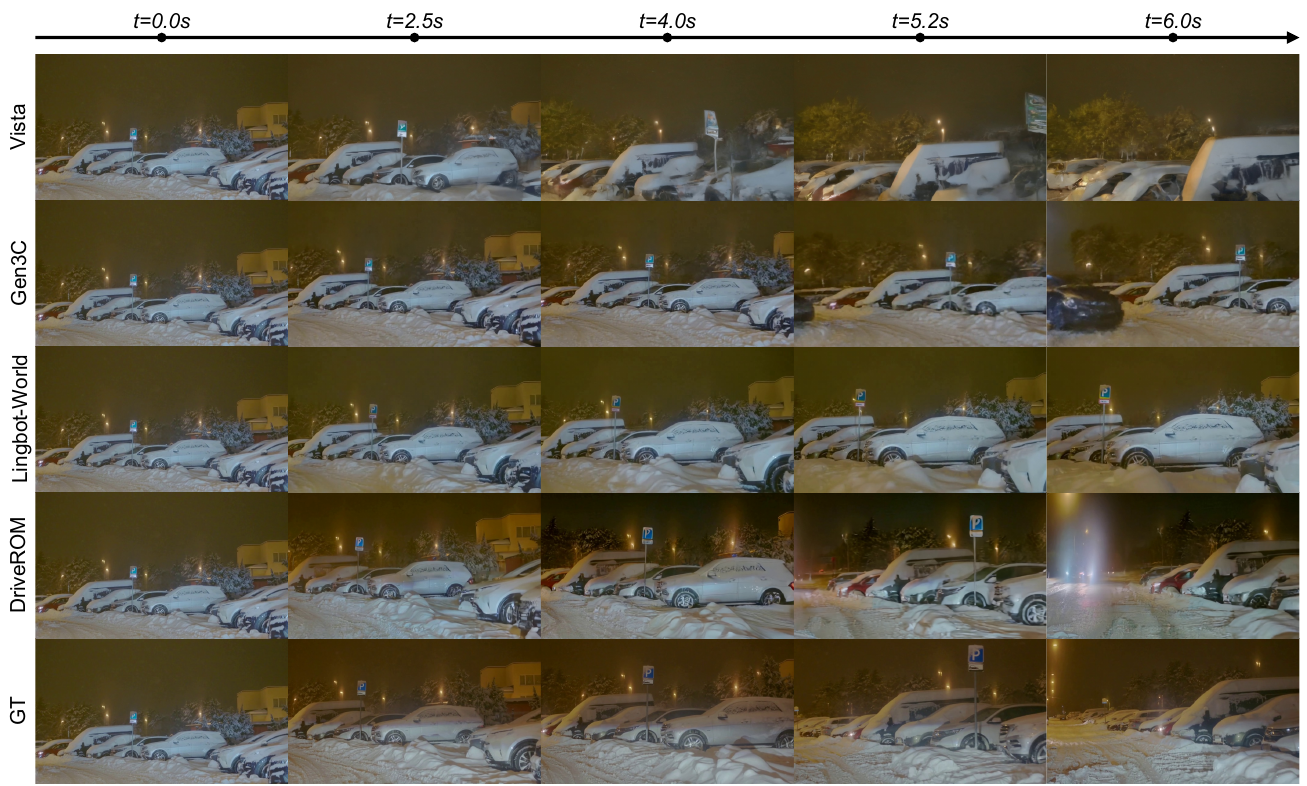}
\caption{Qualitative comparison of I2V methods. Without a log video as input, DriveROM still generates plausible content along the query trajectory, while the other methods either fail to follow the trajectory or to produce a plausible scene.}
\label{fig:qualitative_i2v}
\end{figure}

\subsection{Ablation Studies}

\noindent\textbf{Effectiveness of camera conditioning.}
We conduct all ablations in the V2V setting unless otherwise stated. Table~\ref{tab:camera_ablation} isolates the influence of the two camera signals. Absolute pose alone is stronger than relative ego-motion on nearly every metric, as it locates each frame in a canonical coordinate system, while relative ego-motion only quantifies three increments from the previous frame. Nonetheless, the relative pose signals unveil the inter-frame motion that absolute pose tends to ignore. Combining the two yields the most accurate trajectory control and the best generation quality.

\noindent\textbf{Effectiveness of log memory.}
The first two rows of Table~\ref{tab:variant_ablation} demonstrate the effectiveness of log memory. The I2V row is the no-log mode enabled by context dropout in Stage~1, and the V2V row is the same bidirectional model with additional log input. Leveraging the log improves the pixel-level metrics the most: PSNR rises by $4.41$\,dB, LPIPS halves from $0.378$ to $0.190$, and FVD falls by $53\%$, while RotErr and TransErr remain comparable. This is expected as the gain appears when generations are compared against the recorded ground truth frames, indicating that the V2V mode reproduces the scene identity of the logged place rather than a plausible substitute for it.

\noindent\textbf{Effectiveness of causal generator.}
The last two rows of Table~\ref{tab:variant_ablation} compare the bidirectional V2V teacher with the distilled 4-step AR model. The biggest difference between the two models is that the bidirectional teacher denoises the entire clip at once, whereas the AR model's frame-wise causality forbids looking at future frames. The AR model performs slightly better on PSNR, SSIM, LPIPS, and FVD. As for pose metrics, RotErr and TransErr, the AR model is less accurate than the bidirectional teacher. Since an AR rollout writes each frame to the cache before the next is generated, small pose errors can accumulate along the drive, but the bidirectional model can still revise early frames using later ones and jointly steer the sequence.

\section{CONCLUSION}

We presented \emph{DriveROM}, a log-conditioned driving world model that generates a video of a recorded driving scene along a requested trajectory. Dual-scale camera conditioning couples absolute poses with relative ego-motion within a single canonical frame. Read-only log memory enforces one-way information flow from the log to generated frames, and memory-aware causal generation propagates this asymmetry into the KV cache and distills the bidirectional teacher into a 4-step frame-wise sampler. These design choices yield more accurate trajectory following and better fidelity to the logged place than previous image-to-video and video-to-video baselines. Qualitative trajectory queries that diverge from a recorded path further validate its effectiveness. Limitations include the lack of explicit control over other traffic participants and reliance on single-camera logs. Future work can extend to controllable agents, longer sequences, and multi-camera settings.

%%%%%%%%%%%%%%%%%%%%%%%%%%%%%%%%%%%%%%%%%%%%%%%%%%%%%%%%%%%%%%%%%%%%%%%%%%%%%%%%
% \section*{APPENDIX}

% \section*{ACKNOWLEDGMENT}

%%%%%%%%%%%%%%%%%%%%%%%%%%%%%%%%%%%%%%%%%%%%%%%%%%%%%%%%%%%%%%%%%%%%%%%%%%%%%%%%

\bibliographystyle{IEEEtran}
\bibliography{references}

\end{document}